\documentclass[10pt,twocolumn,letterpaper]{article}
\usepackage{cvpr}
\usepackage{array}
\usepackage{pifont}
\usepackage{makecell}
\usepackage{colortbl}
\usepackage{tabularx}
\newcolumntype{Y}{>{\centering\arraybackslash}X}
\newcolumntype{R}{>{\raggedleft\arraybackslash}X}
\definecolor{oursrow}{HTML}{E8F1F6}
\newcolumntype{L}[1]{>{\raggedright\arraybackslash}p{#1}}
\usepackage{tikz}
\usetikzlibrary{arrows.meta,positioning,fit,backgrounds}

\usepackage{pifont}

\definecolor{oursbg}{gray}{0.93}

\definecolor{cvprblue}{rgb}{0.21,0.49,0.74}
\usepackage[pagebackref,breaklinks,colorlinks,allcolors=cvprblue]{hyperref}

\title{Rethinking Connectome Proofreading: An Evidence-Gathering Vision--Language Agent Surpasses Trained Detectors}
\author{Weidong Guo\textsuperscript{1}, Jiaheng Dai\textsuperscript{1}, Hantao Zhang\textsuperscript{2},\\
Yi Guo\textsuperscript{1}, Yuanyuan Wang\textsuperscript{1}, Ruobing Zhang\textsuperscript{1}, Zeju Li\textsuperscript{1}\\[2pt]
{\small \textsuperscript{1}Fudan University \qquad \textsuperscript{2}EPFL}}
\begin{document}
\twocolumn[{%
\renewcommand\twocolumn[1][]{#1}%
\maketitle
\begin{center}
\includegraphics[width=\textwidth]{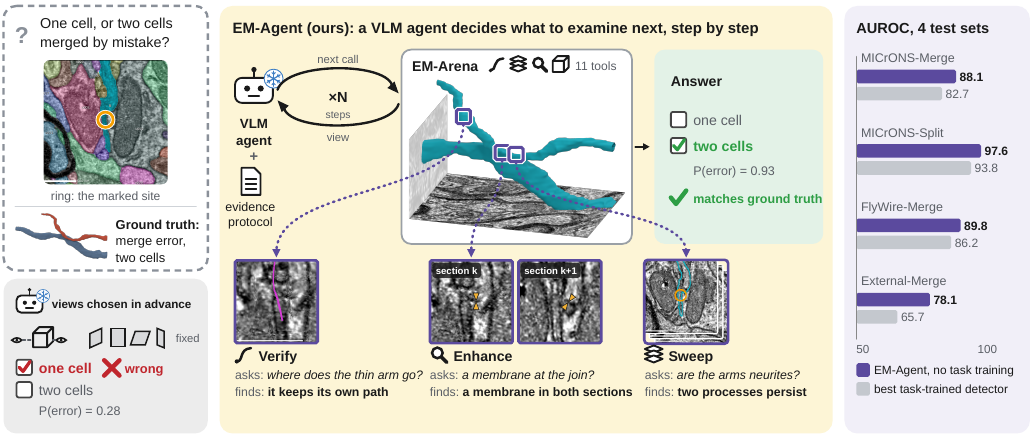}
\captionof{figure}{\textbf{A frozen VLM proofreads by gathering evidence in the electron microscopy (EM) volume.} Given a segmented object (teal) at a marked site: is it one cell or two cells merged by mistake? From views fixed in advance (bottom left), the seven images read by two task-trained detectors, GPT-6.1 answers one cell. As an agent in EM-Arena (centre), the same model selects each tool call from the views returned so far and weighs what it observes against the evidence protocol; below each selected view are the question it pursued and its finding, paraphrased. It resolves a membrane between the two parts in adjacent sections $k$ and $k{+}1$, 40\,nm apart (arrowheads; contrast stretched for display), and concludes that the object spans two cells, as the proofread ground truth (top left), hidden from the agent, confirms. Right: AUROC ($\times100$) of EM-Agent (ours) and of the strongest task-trained detector on each test set (\cref{tab:main}).}
\label{fig:teaser}
\end{center}
\vspace{0.5em}
}]
\begin{abstract}
Proofreading, the correction of segmentation errors, is essential for reconstructing connectomes from electron microscopy (EM) and thus for understanding neural circuits.
Existing methods classify fixed views of each candidate site with detectors trained on annotated errors, whereas expert proofreaders navigate the EM volume and weigh the evidence they find.
We therefore formulate proofreading as evidence gathering and introduce EM-Agent and its environment EM-Arena.
EM-Agent is a frozen vision--language model (VLM) that selects its own views of the raw EM volume in EM-Arena and assesses them against written evidence criteria.
For example, a membrane separating two parts of an object is admissible evidence of two cells only if it persists across consecutive EM sections.
Each decision is returned as an evidence chain, with every claim linked to the views it cites.
On merge errors in mouse visual cortex, EM-Agent achieves an AUROC ($\times100$) of 88.1, compared with 82.7 for the best of five trained detectors and 69.1 for the same VLM given that detector's fixed views.
It also surpasses the detectors on a fly brain, on another mouse-cortex volume and on split errors.
These observations challenge the reliance on detectors trained on annotated errors, and we expect them to encourage a rethinking of proofreading as evidence gathering.
EM-Arena is available at \url{https://github.com/fdu-farm/EM-Agent}; the test sets built from public data and their evidence chains will be released.
\end{abstract}

\section{Introduction}
\label{sec:intro}

A connectome maps every neuron and every synapse (the junction between two neurons) in a volume of brain tissue and is essential for understanding how neural circuits compute.
Connectomes are reconstructed by imaging the tissue with electron microscopy (EM) and automatically segmenting the image volume into cells.
This approach has produced connectomes of a whole fly brain (FlyWire~\cite{dorkenwald2024neuronal}) and of a cubic millimetre of mouse visual cortex (MICrONS~\cite{microns2025functional}).
Even the best segmentations, however, contain errors that must be corrected by hand: a \emph{merge error} joins parts of two cells into one object, and a \emph{split error} divides one cell into several.
This correction, known as proofreading, remains a major bottleneck; for the fly brain alone, it took an estimated 33 person-years~\cite{dorkenwald2024neuronal}.

Automated proofreading methods usually train a detector on errors annotated in the target dataset and classify the image around each candidate site as an error or not~\cite{zung2017error,haehn2018guided,brown2026connectomebench2}.
This practice rests on two beliefs.
The first is that the decision requires a detector trained on annotated errors; recent work accordingly scales such training to more than 700{,}000 labelled proofreading decisions~\cite{brown2026connectomebench2}.
The second is that general-purpose vision--language models (VLMs) fall short of such detectors: on rendered views, the best VLM identifies merge errors in the binary task far less accurately than a ResNet-50 trained on them~\cite{brown2025connectomebench}.

Both beliefs treat the decision as recognising what an error looks like in a fixed image.
Experienced proofreaders, in contrast, gather evidence and rely on two kinds of expertise to do so.
They know where to look, locating a suspicious branch in a 3D view of the reconstruction and stepping through the EM image slices (sections) along it~\cite{dorkenwald2022flywire}.
They also know how to weigh what they see.
Every cell is enclosed by a membrane, visible in EM as a thin dark line, and a membrane separating two parts of an object across consecutive sections indicates two cells.
Its absence, in contrast, is inconclusive, because membranes can be faint, hidden by folds or by stain, or nearly parallel to the section plane.

The evidence is also imperfect at its source.
Serial-section EM, which produced the FlyWire and MICrONS connectomes, cannot cut sections much thinner than 35 to 40\,nm, four to five times the pixel spacing, so a membrane visible in one section can be lost in the next.
The segmentation under review may be wrong, and so may any automated tool that reads the same images.
Pre-rendered views such as those of ConnectomeBench~\cite{brown2025connectomebench} carry cues that a network can learn from labels, but they often omit explicit evidence such as a separating membrane.
A VLM given only these views can neither request more sections nor test its observations against criteria for what constitutes evidence.

We test both beliefs by treating the decision as evidence gathering (\cref{fig:teaser}).
To this end, we introduce EM-Arena, an environment in which a frozen VLM, never trained for proofreading, acts as an agent that investigates the raw EM volume around a candidate site.
This agent, EM-Agent, zooms, steps through sections, renders the object in 3D and traces neurites (the branches of a neuron), selecting each action after observing the result of the previous one.
It judges what it sees by an \emph{evidence protocol} of about 300 words, and all criteria in the protocol derive from one question: would the observation look different if the two parts of the object belonged to one cell rather than two?
We call the investigation of one site a \emph{review}.
Each review ends with an \emph{evidence chain}, and every claim in the chain cites the recorded views it rests on, allowing a proofreader to verify each claim without having to repeat the investigation.

We evaluate EM-Agent on four test sets, three of merge errors (MICrONS, FlyWire and an external mouse-cortex volume) and one of split errors (MICrONS), and find that neither belief holds.
On MICrONS merge errors, the best of five detectors, trained on about 103{,}000 labelled points from this dataset, attains an AUROC ($\times100$) of 82.7 (\cref{tab:main}).
Given the same seven images of the site as two of these detectors, a frozen VLM (GPT-6.1) achieves only 69.1, and given a single EM section, 61.0; investigating the volume itself, the same VLM reaches 88.1.
With unchanged tools and protocol, EM-Agent also surpasses the detectors on the FlyWire and external merge sets, to which they are applied without retraining, and four architectures that we train on MICrONS split errors.
We make three observations below.

(i) A frozen VLM, never trained on annotated errors, surpasses the detectors once it can investigate the volume, especially when the wrongly merged part lies far from the site.
Compared with a fixed sweep of 13 sections, EM-Agent gains 20.4 AUROC points on the half of the errors whose merged part lies farthest from the site (\cref{sec:main,sec:parts}).

(ii) The criteria for what constitutes evidence need not be learned from labels.
Written once as a protocol, they apply unchanged to both error types and all datasets.
With all 11 tools, the protocol lowers the share of reviews resting on an inference it excludes from 41.8\% to 7.7\%, as labelled by an LLM judge (\cref{sec:experiments,sec:parts}).
Most often, this inference reads an absent membrane as evidence of a single cell.

(iii) The decisions of EM-Agent can be checked against the recorded views.
In a blind manual audit, 63 of the 68 sampled claims are supported by the views they cite, and none of them is judged unsupported (\cref{sec:verify,sec:parts}).

These results challenge the view that proofreading decisions require detectors trained on annotated errors, and suggest that benchmarks built on fixed views underestimate general-purpose models.
Moreover, the expertise of proofreaders, once written as criteria, transfers across datasets without new labels.
We expect these observations to encourage a rethinking of proofreading as evidence gathering.
EM-Arena, the three test sets built from public data and the evidence chains of all reviews on these sets, with the views they cite, will be made publicly available on acceptance.

\section{Related Work}
\label{sec:related}

\paragraph{Proofreading as classification.}
Automated proofreading methods are usually trained on proofread data from the dataset to which they are applied~\cite{januszewski2018flood}.
Error detectors classify a 3D crop of a candidate object, with or without the EM~\cite{zung2017error,li2020neuronal,brown2026connectomebench2}, while other networks score candidate joins of fragments~\cite{matejek2019biologically,berman2022bridging,chen2024flytracing} or rank corrections for a proofreader to confirm~\cite{haehn2018guided}.
MergeNet~\cite{rolnick2017morphological} and NEURD~\cite{celii2025neurd} instead decide from the shape of the segment alone, the former with a network and the latter with hand-set rules.
Learned tracers, in turn, move through the raw EM to follow a neurite~\cite{schmidt2024roboem} or to trace a neuron across split errors~\cite{jiang2026probeem}.
In all of these methods, what counts as evidence is fixed by training or by rules, and no decision states its grounds.
EM-Agent instead states the grounds of each decision and uses a tracer only as a tool whose output must be confirmed in the raw EM.

\paragraph{VLMs and investigating agents.}
Most general-purpose VLMs are evaluated on fixed inputs, for example when answering questions about microscopy images~\cite{lozano2024microbench,burgess2025microvqa} or, after training on millions of image--mask pairs, judging the quality of medical segmentations~\cite{chen2026segae}.
In the binary task of ConnectomeBench, they identify merge errors from rendered views far less accurately than a ResNet-50 trained on the same views~\cite{brown2025connectomebench}.
A separate line of work, known as active perception~\cite{bajcsy1988active,aloimonos1988active}, lets the model acquire its own observations.
VLM agents zoom into and search an image~\cite{wu2024vstar,shen2025zoomeye,zheng2025deepeyes,wang2025pixelreasoner}, and cropping where a VLM already attends recovers details that its fixed input loses~\cite{zhang2025mllmsknow}.
Agents also navigate 3D scenes~\cite{das2018embodied,majumdar2024openeqa}, gigapixel pathology slides~\cite{buckley2025giant} and entire medical imaging studies in a viewer, returning evidence that is checked against annotations~\cite{shen2026medopenclaw}.
Benchmarks increasingly score whether a visual answer rests on traceable evidence~\cite{wang2026treebench}.
These agents, however, answer questions about images or write reports, whereas ours judges whether the output of another model, a segmentation, is wrong at a marked location.
In EM proofreading, the deciding membrane is often not visible, and the segmentation under review and the tracer are themselves predictions that can be wrong.
The agent therefore also needs explicit criteria for what constitutes evidence in the EM, which EM-Arena provides in the form of a written evidence protocol with ten criteria (see \cref{sec:protocol,sec:parts}).

\section{Method}
\label{sec:method}

\begin{figure*}[t]
\centering
\includegraphics[width=\textwidth]{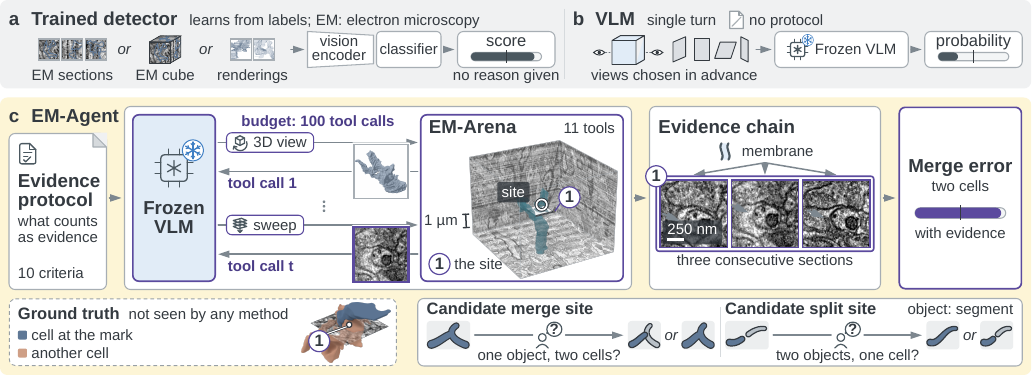}
\caption{\textbf{Three paradigms for judging a candidate site.} (a) A task-trained detector maps EM sections, an EM cube or surface renderings to an error score. (b) A frozen VLM answers in a single turn from views fixed in advance, here the seven views that two of the detectors read. (c) EM-Agent (ours): the same VLM, instructed by the evidence protocol, invokes one of the 11 tools of EM-Arena at a time, conditioning each call on the views returned so far, within a budget of 100 calls. It returns a probability together with an evidence chain, here a membrane resolved in three consecutive sections. The views in (c) are recorded at a MICrONS-Merge site (\ding{172}) other than that of \cref{fig:teaser}. Bottom: the proofread ground truth, withheld from every method, and the decision posed at candidate merge and split sites.}
\label{fig:method}
\end{figure*}

We equip a frozen VLM, through its prompt alone, with the two kinds of expertise introduced in \cref{sec:intro}: how to inspect the volume and what constitutes evidence (\cref{fig:teaser,fig:method}); we call the resulting agent EM-Agent.
EM-Arena provides the tools for inspection (\cref{sec:arena}), the protocol defines valid evidence (\cref{sec:protocol}), and the evidence chain links each decision to the recorded views that it cites (\cref{sec:verify}).

\subsection{Problem formulation}
\label{sec:task}
An automatic segmentation assigns each voxel of an EM volume to an object.
A \emph{merge error} is an object that contains parts of two or more cells, and a \emph{split error} is a cell divided among two or more objects.
We study the decision at a single marked location, which we call a \emph{site}: is the segmentation wrong there?
Formally, a site is a tuple $s=(V,S,B,C,m)$, where $m$ is the marked 3D point, $V$ a subvolume of raw EM centred on $m$ and $S$ the automatic segmentation of $V$.
The object under review, $B$, contains $m$ or lies within 400\,nm of it, and $C$ is a neighbouring object present only at split sites.
In MICrONS and FlyWire, $V$ spans $6.4\times6.4\times5.2\,\mu$m.
At a merge site, $m$ lies on the \emph{reference cell}, the cell that contains $m$ in the proofread segmentation.
This segmentation is hidden from the agent.
The label is local: we group the assigned voxels of $B$ within 1\,$\mu$m of $m$ by their proofread cell and count a cell if it holds at least 100 of them.
A merge site is an error if at least two cells count, one of them the reference cell; the voxels of the other cells form the \emph{foreign part}.
It is a non-error if only the reference cell counts and holds at least 99\% of these voxels (Sec.~S4).
At a split site, $m$ lies at an end of $B$ and $C$ is an object near that end.
The question is whether $B$ and $C$ belong to one cell and should be joined (Sec.~S4).
Both questions thus compare two hypotheses about two parts: they belong either to one cell ($H_1$) or to different cells ($H_2$).
At a split site, the two parts are $B$ and $C$.
At a merge site, the agent must itself locate a candidate boundary in $B$ near $m$, and the parts are the portions of $B$ on either side of it.
The \emph{joint} is the point at which the two parts meet or nearly meet, that is, the cut in $B$ at a merge site or the join of $B$ and $C$ at a split site.
Each method outputs an error score $p\in[0,1]$ for the site, for $H_2$ at merge and $H_1$ at split sites.
For a detector, $p$ is its output.
EM-Agent states the probability $q$ that the two parts belong to different cells ($H_2$), and we then set $p=q$ at merge sites and $p=1-q$ at split sites.

\subsection{EM-Arena}
\label{sec:arena}
Which views decide a site varies from site to site and depends on what has already been seen.
A set of views fixed in advance can miss the decisive ones, and we instead let the VLM choose its own views, interleaving reasoning with tool calls~\cite{yao2023react}.
At step $t$, the VLM receives the history $h_t=(I,o_0,a_1,o_1,\dots,a_{t-1},o_{t-1})$ and selects an action $a_t$, a call to one of 11 tools.
The task instruction $I$ includes the evidence protocol (\cref{sec:protocol}) in the conditions that use it.
The initial observation $o_0$ is an EM section through the mark, 2\,$\mu$m wide, shown beside its segmentation overlay.
EM-Arena executes the call and returns an observation $o_t$ of images and text, with a unique identifier that claims can later cite (\cref{sec:verify}).
The steps for one site form a \emph{review}, which ends when the VLM submits its answer or exhausts its budget of $T=100$ tool calls or 200 returned images.

\begin{figure}[t]
\centering
\includegraphics[width=\linewidth]{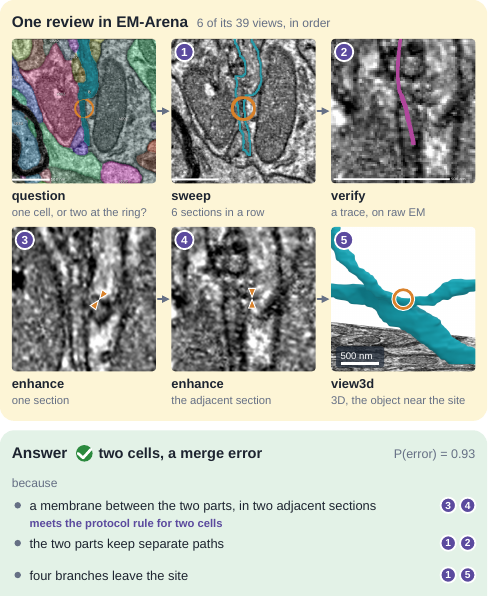}
\caption{\textbf{Anatomy of one review in EM-Arena.} Six of the 39 views recorded at the site of \cref{fig:teaser}, in acquisition order. Top left: the initial view (orange ring: the mark; teal: the object under review). (1)~Sweep steps through consecutive sections; one of six frames shown. (2)~Verify displays the EM along a trace of the neurite tracer (magenta). (3,\,4)~Enhance filters a section to accentuate membranes; two adjacent sections are shown, contrast stretched for display, with arrowheads on a membrane inside the object. (5)~3D view renders the object around the mark (shown as a smooth surface). Bottom: the agent's answer, which agrees with the ground truth (tick), and its claims with the views they cite. The first claim meets the protocol's criterion of a membrane persisting through two or more consecutive EM sections (\cref{sec:protocol}).}
\label{fig:review}
\end{figure}

Two tools are basic.
\emph{Zoom} displays the EM at a chosen point with a field of view of 0.5 to 6\,$\mu$m.
\emph{Sweep} steps through up to 40 consecutive $xy$ sections, acquired 35 to 40\,nm apart, or through $xz$ or $yz$ planes resampled from them.
The 11 tools (Sec.~S1) fall into four groups; \cref{fig:review} shows views from four tools, taken in a single review.

EM inspection comprises zoom, sweep, oblique section and enhance.
Object shape comprises a 3D view and the large-scale shape in a 2--25\,$\mu$m radius of the mark, beyond $V$.
Neurite following comprises the trace, a check of the trace on the EM and the tracer's predicted neurite mask around a point on the trace.
These tools call a neurite tracer~\cite{schmidt2024roboem} that follows a neurite through the raw EM from a seed point.
We train the tracer on 60 MICrONS cells disjoint from all test cells and use it unchanged on every test set (Sec.~S1).
Data queries list nearby objects and run Python code on the EM and the segmentation of the subvolume.

\subsection{The evidence protocol}
\label{sec:protocol}
The tools give the VLM access to any part of the subvolume and to the coarse shape around it, but do not say how to interpret what it observes.
Without the protocol, for example, the VLM often takes the absence of a visible membrane as proof that the two parts belong to one cell.
This conclusion does not follow, for the reasons explained in \cref{sec:intro}~\cite{dorkenwald2022flywire}.

We write the evidence protocol as a text of about 300 words.
All of its criteria derive from one question: would the observation look different if the two parts belonged to one cell ($H_1$) or to two ($H_2$)?
An observation that would look the same under both is not evidence.
A membrane between the parts passes this test if it persists through two or more consecutive acquired $xy$ sections, since such a membrane is far likelier under $H_2$; resampled $xz$ or $yz$ planes do not count.
The absence of a visible membrane is expected under $H_1$ but also common under $H_2$ for the reasons above, so the protocol does not count it as evidence of one cell.

Three factors limit the evidential value of an observation, and the ten criteria of the protocol address them (Tab.~S1).
First, the image is coarse in depth: a section is 35 to 40\,nm thick, so a membrane at a small angle to the section plane appears as a broad grey band instead of a sharp line.
Second, the segmentation under review and the tracer are both predictions computed from the EM, and both make errors, so their outputs count only where the raw EM confirms them.
A boundary between supervoxels, the fragments joined into $B$, therefore only indicates where to look.
Similarly, a trace seeded in one part may leave $B$ at the joint and continue into a different object instead of the other part.
We count this as evidence of two cells only if a second trace, seeded in the other part, and the raw EM also show the parts as separate.
Third, local shape is ambiguous, because neurites branch and taper and a piece of another cell joined to $B$ can look like a branch.
We call a point where a branch of $B$ leaves the region within about 1\,$\mu$m of the mark an \emph{exit}.
An exit whose direction and diameter do not match those of the neurite followed to the joint suggests material of a second cell, but is not conclusive.
The protocol therefore requires the agent to inspect every exit and to follow both parts.

We state the criteria in natural language instead of code, so that a domain expert can revise them and the VLM can decide how they apply to each site.
Where published proofreading practice exists, the criteria follow it~\cite{dorkenwald2022flywire,microns2025functional,schneidermizell2016quantitative,scheffer2020hemibrain} (sources in Tab.~S2).
They name no dataset and no case and stay unchanged across both tasks and all four test sets.
The instructions of the sets differ only in the question, the tissue and the stated section thickness (Secs.~S2, S5 and S15).

\subsection{The evidence chain}
\label{sec:verify}
A score $p$ alone does not show which observations support it.
Each review therefore returns its probability $q$, from which $p$ follows (\cref{sec:task}), together with a set of claims $\mathcal{K}=\{k_i\}$.
Each claim $k_i$ states a finding, names the hypothesis it supports ($H_1$ or $H_2$) and cites a set $O_i\subseteq\{o_0,\dots,o_n\}$ of recorded observations.
Under the protocol, a claim also names one of nine claim types, kinds of observation such as membrane, exits or trace (Sec.~S2).
The submission tool rejects any claim lacking its hypothesis or required type.
This format follows attributed generation, in which statements cite their sources~\cite{gao2023alce}; tool-using agents cite tool outputs~\cite{yu2026tracer} and visual reasoning cites the image regions it rests on~\cite{wang2026treebench}.
In our case, however, the sources are views recorded and labelled by EM-Arena itself, so every citation can be checked against the record.
We call the link from the decision, through its claims, to the recorded views that they cite the \emph{evidence chain} (\cref{fig:review}, bottom).

\section{Experimental Setup}
\label{sec:experiments}

\begin{table}[t]
\centering
\scriptsize
\setlength{\tabcolsep}{2.3pt}
\caption{\textbf{Test sets.} Mouse cortex: visual cortex. Resolution: voxel size of the agent's EM. Cells: proofread cells, or annotated neurites for External-Merge. Detectors: ``held-out cells'' means no model is trained on the cell of a site that it scores (\cref{sec:experiments}); ``not retrained'' means that the MICrONS detectors are applied as trained.}
\label{tab:datasets}
\begin{tabularx}{\linewidth}{@{}llYYYl@{}}
\toprule
Test set & Tissue & Resolution (nm) & Sites (errors) & Cells & Detectors \\
\midrule
MICrONS-Merge & mouse cortex & $8\times8\times40$ & 91 (46) & 29 & held-out cells \\
MICrONS-Split & mouse cortex & $8\times8\times40$ & 40 (20) & 22 & held-out cells \\
FlyWire-Merge & fly brain & $8\times8\times40$ & 40 (20) & 15 & not retrained \\
External-Merge & mouse cortex & $8\times8\times35$ & 35 (20) & 30 & not retrained \\
\bottomrule
\end{tabularx}
\end{table}

\paragraph{Datasets and ground truth.}
We construct four test sets (\cref{tab:datasets}).
\emph{MICrONS-Merge} and \emph{MICrONS-Split} come from the MICrONS cubic millimetre of mouse visual cortex~\cite{microns2025functional}, and \emph{FlyWire-Merge} from the FlyWire segmentation~\cite{dorkenwald2024neuronal} of the FAFB (full adult fly brain) volume~\cite{zheng2018fafb}.
\emph{External-Merge} comes from an unpublished EM dataset of mouse visual cortex; its merge errors are those of a segmentation network trained on another volume.
For MICrONS-Merge, we select sites with a sixth 3D error detector, which is not among the five detectors compared below; the agent never sees its scores.
Most sites are alarms of this detector; the others are errors that it misses and non-errors that it scores below its threshold (Sec.~S4).
For the other three test sets, we choose sites without a detector.
Their error sites are locations that proofreaders corrected (FlyWire-Merge, MICrONS-Split) or junctions of two annotated cells in the segmentation (External-Merge).
Their non-error sites are neurite branch points with no error nearby (FlyWire-Merge, External-Merge) or, for MICrONS-Split, pairs of nearby objects from different cells.
We derive labels by comparing the automatic segmentation shown to the agent with a reference, which is the proofread segmentation at a fixed date for MICrONS and FlyWire and the dense annotation for the external mouse-cortex dataset (Secs.~S4, S5 and S15).

\paragraph{Task-trained detectors.}
We compare against five published architectures for merge errors, trained by three-fold cross-validation over 407 proofread MICrONS cells.
Each of the 29 test cells is thus held out from the model that scores it.
Each fold model is trained on about 103{,}000 points, labelled positive within 300\,nm of a known merge error and negative if none lies within 600\,nm (Sec.~S7).
The 3D CNN of Zung \etal~\cite{zung2017error} and Swin UNETR~\cite{hatamizadeh2022swin} read a 0.96\,$\mu$m cube of EM around the mark together with the mask of $B$.
MergeNet~\cite{rolnick2017morphological} reads the mask alone.
Following ConnectomeBench~\cite{brown2025connectomebench,brown2026connectomebench2}, ViT-B/16~\cite{dosovitskiy2021image} and \mbox{ResNet-50}~\cite{he2016deep} read seven $224\times224$ images of the same cube.
Three are renderings of the surface of $B$, and four are EM sections with the mask of $B$.
On FlyWire-Merge and External-Merge, the MICrONS models are applied without retraining (Secs.~S5 and S15).
For split sites, we train ViT-B/16, ResNet-50, the 3D CNN and Swin UNETR on inputs that distinguish both objects, using 1,653 labelled pairs of objects from 354 cells disjoint from the test cells (Sec.~S7).

\providecommand{\std}[1]{\,{\tiny$\pm$#1}}
\begin{table*}[t]
\centering
\scriptsize
\setlength{\tabcolsep}{3pt}
\caption{\textbf{EM-Agent, a frozen VLM that investigates the volume, surpasses every task-trained detector.} All metrics $\times100$; $\uparrow$: higher is better. Accuracy at a threshold tuned on the other cells (\cref{sec:experiments}). All VLM rows use frozen GPT-6.1. VLM rows report the mean and, in small type, the standard deviation over three runs (two for the fixed sweep; Secs.~S13 and S14); the detectors are deterministic. \textbf{Bold}: best per column. A dash marks a method not evaluated: MergeNet's input and the merge-task seven views mark only $B$, whereas a split site concerns $B$ and $C$. The four split detectors are trained on split labels, with inputs that distinguish $B$ and $C$ (Sec.~S7).}
\label{tab:main}
\begin{tabularx}{\textwidth}{@{}lYYYYYYYYY@{}}
\toprule
 & \multicolumn{5}{c}{Detectors trained on the dataset} & \multicolumn{4}{c}{Detectors not retrained} \\
\cmidrule(lr){2-6}\cmidrule(l){7-10}
 & \multicolumn{3}{c}{MICrONS-Merge} & \multicolumn{2}{c}{MICrONS-Split} & \multicolumn{2}{c}{FlyWire-Merge} & \multicolumn{2}{c}{External-Merge} \\
\cmidrule(lr){2-4}\cmidrule(lr){5-6}\cmidrule(lr){7-8}\cmidrule(l){9-10}
Method & AUROC\,$\uparrow$ & AP\,$\uparrow$ & Acc.\,$\uparrow$ & AUROC\,$\uparrow$ & AP\,$\uparrow$ & AUROC\,$\uparrow$ & AP\,$\uparrow$ & AUROC\,$\uparrow$ & AP\,$\uparrow$ \\
\midrule
\multicolumn{10}{@{}l}{\textit{Task-trained detectors}}\\
3D CNN~\cite{zung2017error}              & 72.8 & 74.0 & 59.3 & 93.8 & 94.9 & 69.5 & 69.2 & 59.7 & 69.0 \\
MergeNet~\cite{rolnick2017morphological} & 81.5 & 80.8 & 63.7 & -- & -- & 79.2 & 80.8 & 61.7 & 73.0 \\
Swin UNETR~\cite{hatamizadeh2022swin}    & 69.6 & 69.0 & 65.9 & 87.8 & 80.8 & 76.0 & 70.2 & 58.0 & 69.2 \\
ViT-B/16~\cite{dosovitskiy2021image}     & 80.3 & 83.8 & 74.7 & 89.0 & 87.9 & 85.5 & 86.2 & 65.7 & 78.0 \\
ResNet-50~\cite{he2016deep}              & 82.7 & 85.2 & 71.4 & 82.8 & 77.3 & 86.2 & 87.9 & 65.0 & 77.5 \\
\midrule
\multicolumn{10}{@{}l}{\textit{Frozen VLM without interaction}}\\
Fixed view & 61.0\std{5.0} & 60.4\std{4.7} & 56.4\std{8.9} & 60.1\std{4.3} & 59.9\std{3.0} & 56.8\std{1.6} & 59.3\std{1.2} & 56.1\std{2.7} & 64.5\std{3.2} \\
Seven views & 69.1\std{1.7} & 68.5\std{0.9} & 65.2\std{4.4} & -- & -- & 82.5\std{2.3} & 80.6\std{0.7} & 65.7\std{1.9} & 68.0\std{1.4} \\
Fixed sweep (13 sections) & 83.2\std{0.9} & 81.3\std{1.8} & 74.7\std{3.1} & 69.1\std{0.4} & 62.1\std{0.1} & 66.4\std{2.7} & 67.7\std{1.7} & 63.4\std{3.7} & 77.2\std{0.6} \\
\midrule
\multicolumn{10}{@{}l}{\textit{Frozen VLM in EM-Arena}}\\
Investigate only & 83.7\std{2.5} & 85.1\std{1.5} & 76.6\std{5.4} & 81.2\std{0.8} & 80.0\std{3.0} & \textbf{92.6}\std{0.6} & \textbf{92.7}\std{0.9} & 72.7\std{2.0} & 76.4\std{2.0} \\
\rowcolor{oursbg} EM-Agent (ours) & \textbf{88.1}\std{4.7} & \textbf{87.6}\std{4.7} & \textbf{81.3}\std{1.9} & \textbf{97.6}\std{1.2} & \textbf{97.7}\std{1.2} & 89.8\std{2.8} & 91.8\std{2.1} & \textbf{78.1}\std{3.1} & \textbf{82.1}\std{2.1} \\
\bottomrule
\end{tabularx}
\end{table*}

\paragraph{Agent and ablation conditions.}
Unless stated otherwise, every condition uses GPT-6.1, which acts only through EM-Arena (Sec.~S8).
Three single-turn conditions provide neither tools nor the protocol. In the \emph{fixed view}, the VLM sees only $o_0$, as in ConnectomeBench~\cite{brown2025connectomebench} except that $o_0$ shows EM instead of surface renderings. In the \emph{seven views}, it sees the input of \mbox{ViT-B/16} and \mbox{ResNet-50}, so that the VLM and these two detectors decide from the same images.
The \emph{fixed sweep} shows it the 13 consecutive sections centred on the mark, each 1.02\,$\mu$m wide, as raw EM with the outline of $B$ (and of $C$ at split sites); it covers twice the depth of the agent's median sweep (Sec.~S14).
Four agent conditions, in which the VLM investigates the volume itself, form a $2\times2$ design: tool set (zoom and sweep, or all 11 tools) $\times$ protocol (absent or present; Sec.~S2).
Without the protocol, \emph{investigate only} uses zoom and sweep, and \emph{investigate + tools} uses all 11 tools.
With it, \emph{investigate + protocol} uses zoom and sweep and omits the protocol's paragraph on the tracer, whose tools it lacks.
The \emph{full agent}, EM-Agent, uses all 11 tools with the full protocol, whose text, shared by all test sets, was fixed before evaluation (Sec.~S6).
The \emph{inverted protocol} uses all 11 tools with each criterion inverted~\cite{webson2022prompt}, so that, e.g., an absent membrane indicates one cell.

\paragraph{Evaluation metrics.}
We evaluate all methods from their $p$ on the same sites, using AUROC ($\times100$) as the primary metric and average precision (AP) as the secondary one.
The main conditions are repeated, and the table captions give the number of runs (Sec.~S13).
Two further measures assess the \emph{findings} of a review: a findings classifier and an LLM judge.
A finding is the text of a claim with every statement of the decision removed (Sec.~S12).
The \emph{findings classifier} is a logistic regression on TF-IDF word features of the findings of each review.
It is trained and evaluated per condition by leave-one-cell-out cross-validation, and its AUROC measures how well the findings alone predict the ground-truth label.
This measure adapts simulatability tests, which ask whether an explanation alone lets an observer predict the label~\cite{hase2020evaluating,hase2020leakage}.
An LLM judge~\cite{zheng2023judging}, DeepSeek Flash, assigns each finding on MICrONS-Merge to one of the ten criteria of the original, non-inverted protocol (rows of Tab.~S1) or to none.
The judge applies these rows unchanged to every condition (Sec.~S12).
Four of these rows describe inferences that the protocol excludes, such as taking an absent membrane as evidence of one cell.
A review contains an \emph{excluded inference} when one of its findings falls into these four rows and favours the review's decision.
For the evidence chain, we score each MICrONS-Merge review by its claim balance, its number of claims for $H_2$ minus that for $H_1$, divided by their sum (zero without claims).
The \emph{chain AUROC} is the AUROC of this score against the label (Sec.~S12).
One author also audits all claims of a stratified sample of full-agent reviews against their cited views, blind to the label and $p$ (Sec.~S12).
As neither the detector scores nor the stated $p$ is calibrated, we compute accuracy, precision and recall on MICrONS-Merge with a \emph{tuned threshold}, chosen separately for each method and held-out cell to maximise accuracy on the other 28 test cells (Sec.~S10).

\section{Results}
\label{sec:results}
\subsection{Main results}
\label{sec:main}
\begin{figure}[t]
\centering
\includegraphics[width=\linewidth]{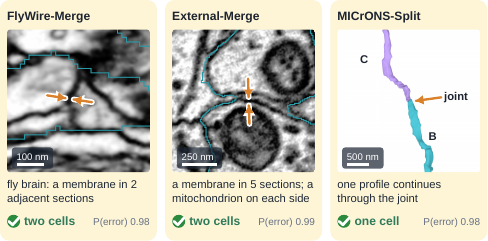}
\caption{\textbf{The same agent and protocol transfer to a fly brain, another mouse volume and split errors.} One error per test set. Merge sets: the cited section at the joint, with the object in teal and arrows on the reported membrane. MICrONS-Split: objects $B$ and $C$ at their joint. Below: the agent's finding and decision.}
\label{fig:cross}
\end{figure}

EM-Agent surpasses every task-trained detector in both AUROC and AP on all four test sets (\cref{tab:main}).
On MICrONS-Merge, it reaches an AUROC of 88.1 against 82.7 for the best detector (ResNet-50), although each detector is trained on about 103{,}000 labelled points.
The lead carries over to binary decisions: at a tuned threshold, the agent classifies 81.3\% of these sites correctly, against 74.7\% for ViT-B/16.
The agent stays ahead where the detectors are applied without retraining, with 89.8 against 86.2 on FlyWire-Merge and 78.1 against 65.7 on External-Merge, and on MICrONS-Split, where the detectors are trained for the task, with 97.6 against 93.8 for the 3D CNN.
\Cref{fig:cross} shows an example from each of these three sets.

\begin{figure*}[t]
\centering
\includegraphics[width=\textwidth]{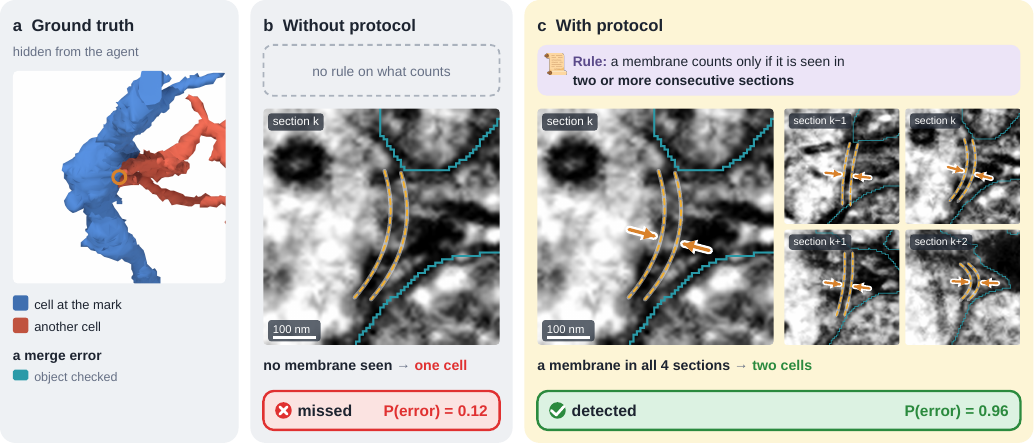}
\caption{\textbf{The protocol changes how the same VLM reads the same sections.} One MICrONS-Merge error. (a)~Proofread ground truth, withheld from the agent: the cell at the mark (blue) and a second cell (red). (b,\,c)~Reviews with all 11 tools, without and with the evidence protocol. Both sweep the same consecutive sections (raw EM; object outlined in teal). In section $k$ alone (left, enlarged), the membrane appears only as a faint grey band. Without the protocol, the VLM takes this as the absence of a membrane and answers one cell; with it, the VLM examines sections $k{-}1$ to $k{+}2$, resolves the membrane in all four and answers two cells. Dashed guides and arrows (ours) follow the proofread boundary between the two cells in each section; they are added for the reader and are not shown to the VLM.}
\label{fig:qual}
\end{figure*}

\subsection{Ablation study}
\label{sec:parts}
\begin{table}[t]
\centering
\scriptsize
\setlength{\tabcolsep}{1.4pt}
\caption{\textbf{Investigation raises the AUROC; the protocol reduces excluded inferences in the evidence that the agent reports.} GPT-6.1 on MICrONS-Merge. Views: fixed images given in one turn, or tools for investigation (2 tools: zoom and sweep). AUROC ($\times100$): of $p$. Findings: AUROC ($\times100$) of the findings classifier. Excl.: share of reviews with an excluded inference supporting the decision (LLM judge). Chain: chain AUROC ($\times100$) of the claim balance. Calls: mean tool calls per site. AUROC and Findings are means over three runs (two for the fixed sweep, one for the other ablations); Excl., Chain and Calls are computed on the first run (Secs.~S12 and S13). \textbf{Bold}: best per column.}
\label{tab:conditions}
\begin{tabular*}{\linewidth}{@{\extracolsep{\fill}}llccccc@{}}
\toprule
Condition & Views & AUROC\,$\uparrow$ & Findings\,$\uparrow$ & Excl.\,(\%)\,$\downarrow$ & Chain\,$\uparrow$ & Calls \\
\midrule
Fixed view & 1 section & 61.0 & -- & -- & -- & 0 \\
Seven views & 7 images & 69.1 & -- & -- & -- & 0 \\
Fixed sweep & 13 sections & 83.2 & -- & -- & -- & 0 \\
\midrule
Investigate only & 2 tools & 83.7 & 64.9 & 57.1 & 62.0 & 16.1 \\
Investigate + tools & 11 tools & 84.6 & 80.6 & 41.8 & 67.1 & 26.1 \\
Investigate + protocol & 2 tools & 87.9 & 82.9 & 15.4 & 80.0 & 28.0 \\
\rowcolor{oursbg}
Full agent (ours) & 11 tools & \textbf{88.1} & \textbf{86.5} & \textbf{7.7} & \textbf{81.7} & 39.3 \\
\midrule
Inverted protocol & 11 tools & 79.5 & 68.4 & 53.8 & 73.6 & 20.5 \\
\bottomrule
\end{tabular*}
\end{table}

\paragraph{Fixed input versus investigation.}
The same VLM performs very differently depending on how it sees the site.
On MICrONS-Merge, it reaches only 61.0 from the fixed view and 69.1 from the seven views of two detectors, below every detector; investigating the volume itself, it achieves 83.7 without the protocol and 88.1 as the full agent (\cref{tab:conditions}).
The pattern holds on every test set, where the full agent exceeds the fixed view by 22 to 38 points (\cref{tab:main}).
A longer fixed input does not close this gap: a fixed sweep of 13 consecutive sections, given in one turn, reaches only 66.4 on FlyWire-Merge, against 92.6 for investigate only (Secs.~S5 and S14).
On FlyWire-Merge, the foreign part lies farther from the mark than on MICrONS-Merge (median 198\,nm against 8\,nm), so a fixed sweep sees less of it, whereas the agent can move its views there.
The gain is largest where the evidence lies away from the mark.
We split each merge test set's errors at the median distance from the mark to the foreign part and score each half against the set's non-errors (Sec.~S14).
Weighted over the three merge sets, the full agent leads the fixed sweep by 20.4 AUROC points on the far half and by 2.4 points on the near half of the errors.

\paragraph{Written expertise.}
With zoom and sweep alone, adding the protocol raises the AUROC on MICrONS-Merge from 83.7 to 87.9, above every detector.
It also changes what the agent accepts as evidence.
Without the protocol, an excluded inference supports the decision in 57.1\% of the reviews with zoom and sweep and in 41.8\% with all 11 tools; with it, in 15.4\% and 7.7\% (\cref{tab:conditions}).
Most often, an absent membrane is read as one cell: in 46 reviews under investigate only, against 2 for the full agent (Sec.~S12).
The evidence that remains is also more informative: the findings alone predict the label with an AUROC of 64.9 under investigate only and 86.5 for the full agent.
The content of the text matters, not its presence: the inverted protocol raises the share of excluded inferences from 41.8\% to 53.8\%, as it prescribes, and lowers the decision AUROC from 84.6 to 79.5.
\Cref{fig:qual} shows an example: without the protocol, the VLM reads an absent membrane as one cell ($p=0.12$); with it, the VLM finds a membrane that persists through four consecutive sections and answers two cells ($p=0.96$).

\paragraph{Checkable decisions.}\label{sec:audit}
The claims carry the decision: the chain AUROC, computed from the claims alone, rises from 62.0 under investigate only to 81.7 for the full agent (\cref{tab:conditions}).
The cited views also support the claims.
In a blind audit of 17 sampled full-agent reviews, 63 of their 68 claims are judged supported by their cited views, five undecidable from them and none unsupported; a second rater, Claude Opus 5.5, agrees on 58 of the 68 claims (Sec.~S12).

\section{Conclusion}
\label{sec:discussion}

We have revisited proofreading as evidence gathering.
In EM-Arena, a frozen VLM investigates the EM volume around a candidate site, judges its observations against a written evidence protocol and links each decision to recorded views that a proofreader can check.
With the same tools and protocol, EM-Agent surpasses every task-trained detector in AUROC and AP on all four test sets, which cover merge errors in mouse and fly and split errors in mouse.

\paragraph{Rethinking proofreading.}
These results answer three questions that may encourage a rethinking of proofreading.
\emph{Are annotated errors necessary to decide a candidate site?}
Not for the decision itself.
A short evidence protocol, written once, allows a frozen VLM to surpass merge detectors trained on about 103{,}000 labelled points, and it applies unchanged to a fly brain and an external volume.
Writing down the criteria that proofreaders apply may therefore be as valuable as annotating more errors.
\emph{Are general-purpose VLMs unsuited to proofreading?}
Not when they can gather evidence.
From a fixed view, the same VLM ranks below every detector on MICrONS-Merge; investigating the volume, it surpasses them all.
Evaluations on fixed views may thus measure the input as much as the model.
\emph{Can a decision be checked?}
Yes.
Each decision comes with an evidence chain, and in our audit no claim is judged unsupported by the views it cites.
A proofreader can then verify a decision from a few cited views rather than trust a score.
We hope that EM-Arena and its evidence chains help other groups study connectome proofreading in this way.

\paragraph{Limitations and outlook.}
The accuracy of EM-Agent follows that of its VLM: with Claude Opus 5.5 or Kimi~K3.1~Pro, it gains about 20 AUROC points over the same VLM on a fixed view but stays below GPT-6.1 (Sec.~S8).
Since the VLM is used without training, however, a stronger one can replace it directly.
EM-Agent is also slower than a detector, with an estimated 1.8 minutes of generation per review against seconds, so the two complement each other: a detector screens the whole volume, and EM-Agent reviews the sites it flags and returns the views on which a proofreader can verify each decision.
Beyond judging a site, the same combination of tools and written criteria may extend to the corrections that follow, such as where to cut a merged object and which fragments to join.

\newpage

\section*{LLM Usage Statement}
We used coding assistants (Claude Code, Anthropic; Codex, OpenAI) to generate and debug code, to support the experiments and the preparation of figures, to draft and edit parts of the text, to check references and to obtain feedback on drafts.
The authors defined the research question, the method, the evidence protocol and the claims, and verified all code, results, citations and text.
No EM data or labels are LLM-generated; the LLM judge (\cref{sec:experiments}) is used only to evaluate the findings that the agent states.

{\small
\bibliographystyle{ieeenat_fullname}
\bibliography{main}
}
\end{document}